\documentclass[11pt,a4paper]{article}

\usepackage[T1]{fontenc}
\usepackage{lmodern}
\usepackage[margin=24mm]{geometry}
\usepackage{microtype}
\usepackage{amsmath,amssymb}
\usepackage{graphicx}
\usepackage[table]{xcolor}
\usepackage{booktabs,tabularx}
\usepackage[font=small,labelfont=bf]{caption}
\usepackage[numbers,sort&compress]{natbib}
\usepackage{xurl}
\usepackage[hidelinks]{hyperref}

\definecolor{tableNavy}{HTML}{24465B}
\definecolor{tableTint}{HTML}{F1F5F8}
\definecolor{tableRule}{HTML}{BAC8D2}
\newcolumntype{C}{>{\centering\arraybackslash}X}
\newcommand{\researchtablestyle}{%
  \small
  \arrayrulecolor{tableRule}%
  \setlength{\aboverulesep}{0pt}%
  \setlength{\belowrulesep}{0pt}%
  \setlength{\extrarowheight}{3pt}%
}
\newcommand{\tcell}[1]{\textcolor{white}{\textbf{#1}}}

\title{Calibration-Guided Abstention for\\ Aerial--Ground Person Re-Identification}
\author{%
  Mohammad Sabbir Hossain\textsuperscript{1,*},
  Md Rashidunnabi\textsuperscript{1,2},
  Meer Shariful Haque\textsuperscript{3},\\
  Mohammad Nurul Hassan\textsuperscript{4} and
  Sadman Rashik\textsuperscript{1}\\[0.8em]
  \small\textsuperscript{1} University of Beira Interior, Covilh\~{a}, Portugal\\
  \small\textsuperscript{2} Instituto de Telecomunica\c{c}\~{o}es, Covilh\~{a}, Portugal\\
  \small\textsuperscript{3} Instituto Superior de Engenharia do Porto (ISEP), Polytechnic of Porto, Portugal\\
  \small\textsuperscript{4} Iscte---Instituto Universit\'{a}rio de Lisboa, Portugal\\[0.5em]
  \small\textsuperscript{*} Correspondence \href{mailto:sabbir.hossain@ubi.pt}{sabbir.hossain@ubi.pt}\\
  \small\href{mailto:md.rashidunnabi@ubi.pt}{md.rashidunnabi@ubi.pt} (M.R.)\quad
  \href{mailto:sadman.rashik@ubi.pt}{sadman.rashik@ubi.pt} (S.R.)\\
  \small\href{mailto:1260383@isep.ipp.pt}{1260383@isep.ipp.pt}\quad
  \href{mailto:mnhnl@iscte-iul.pt}{mnhnl@iscte-iul.pt}%
}
\date{}

\hypersetup{
  pdftitle={Calibration-Guided Abstention for Aerial-Ground Person Re-Identification},
  pdfauthor={Mohammad Sabbir Hossain, Md Rashidunnabi, Meer Shariful Haque, Mohammad Nurul Hassan, Sadman Rashik},
  pdfkeywords={person re-identification, aerial-ground cameras, selective prediction, confidence estimation, visual surveillance}
}

\begin{document}
\maketitle

\begin{abstract}
Aerial--ground person re-identification produces identity rankings despite substantial differences in viewpoint and image quality. We evaluate post-hoc abstention in a closed-set setting, where each query identity is present in the gallery. On AG-ReID, a ResNet-50 is trained on 139 identity strings; two disjoint groups of 30 training strings are reserved for confidence fitting and threshold selection. Full-coverage Rank-1 accuracy is 0.681 for aerial-to-ground retrieval and 0.675 in the reverse direction. The margin between the two highest identity scores achieves the lowest pooled area under the risk--coverage curve, 0.106. At a 5\% empirical calibration target, it accepts 22.6\% of test queries with three errors. A seven-feature logistic score accepts 40.7\% with 5.6\% error, comprising 4.4\% and 6.7\% in the two directions. Crop measurements provide little additional ranking benefit. A separately trained AG-ReID.v2 model also favors the margin over the seven-feature score by area under the risk--coverage curve. Dependent queries, data-dependent thresholds, and differences between calibration and test galleries prevent interpreting the reported binomial bounds as risk guarantees. The results support empirical abstention with direction-specific evaluation; they do not establish certified risk control. Source code and fixed identity splits are publicly available at \url{https://github.com/MdRashidunnabi/calibration-guided-abstention}.

\smallskip
\noindent\textbf{Keywords.} person re-identification, aerial--ground cameras, selective prediction, confidence estimation, visual surveillance
\end{abstract}

\section{Introduction}
\label{sec:intro}

Person re-identification (ReID) matches images of the same person across cameras. Established benchmarks such as Market-1501 primarily evaluate ground-camera retrieval \citep{zheng2015market}. Aerial--ground retrieval introduces larger differences in viewpoint, resolution, scale, blur, and visible clothing. In AG-ReID, an unmanned aerial vehicle (UAV) operating at 15--45\,m and a ground-level closed-circuit television (CCTV) camera record complementary views of the same scene \citep{nguyen2023agreid,nguyen2024agreidv2}. These differences can produce ambiguous identity rankings even when the correct person is represented in the gallery.

Rank-1 accuracy and mean average precision (mAP) summarize retrieval when every query receives a ranking. They do not indicate which predictions should be withheld. Selective prediction adds an abstention decision: an identity is returned only when its confidence exceeds a threshold \citep{chow1970reject,elyaniv2010selective,geifman2017selective}. Coverage is the proportion of queries accepted, and selective risk is the error rate among accepted queries. In the closed-set setting studied here, abstention addresses uncertainty in the ranking rather than absence of the query identity from the gallery.

\begin{figure}[htbp]
\centering
\includegraphics[width=\textwidth]{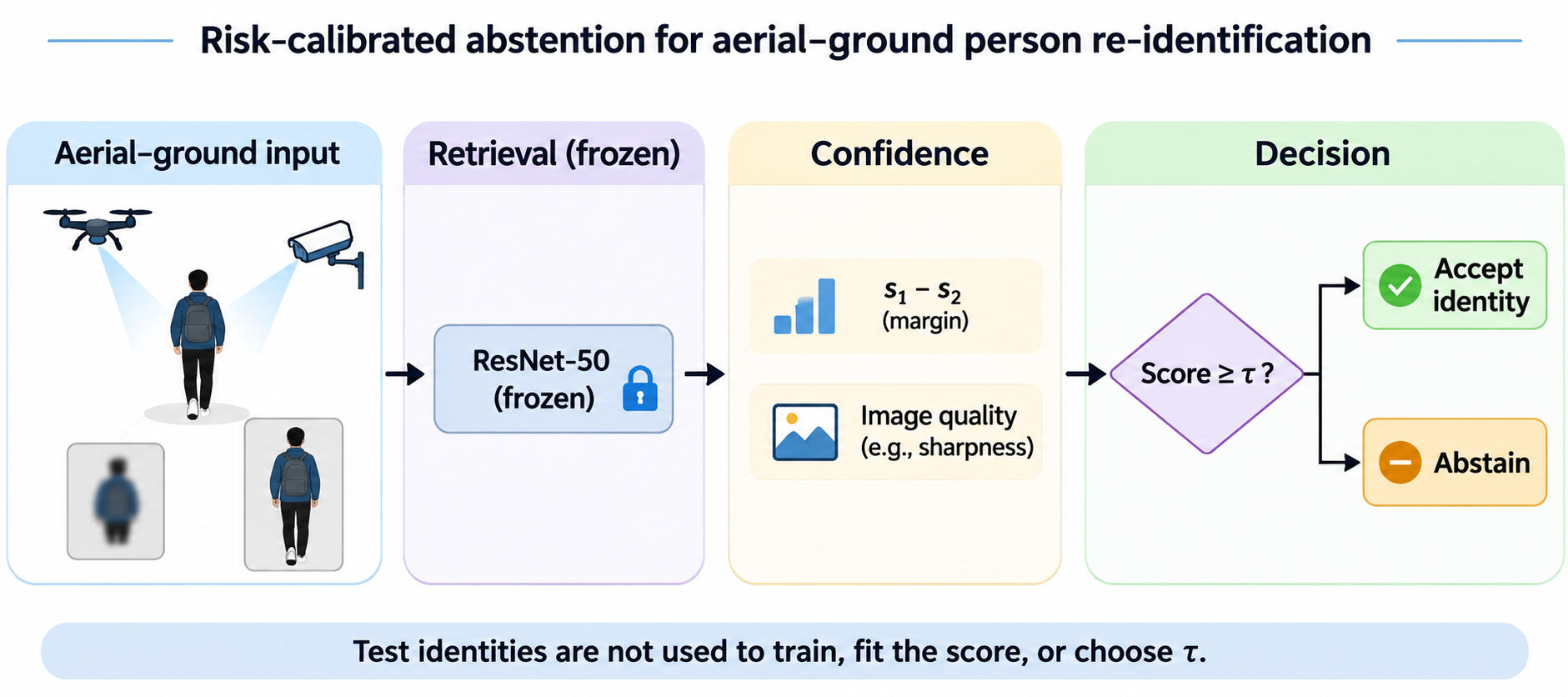}
\caption{Post-hoc selective retrieval. A frozen encoder scores opposite-view gallery identities; a confidence rule accepts or withholds the top identity. Thresholds are estimated from held-out training identity strings. Every evaluated query has a positive gallery image.\label{fig:intro}}
\end{figure}

We study whether retrieval scores and simple crop measurements support this decision without retraining the feature extractor. A frozen ResNet-50 embeds each query and the opposite-view gallery. For each gallery identity, its score is the maximum cosine similarity over that identity's images. Confidence is computed from the resulting identity-score list, optionally supplemented by query-crop measurements. Confidence fitting and threshold selection use separate groups of official training identity strings excluded from backbone training (Figure~\ref{fig:intro}). The experiments compare confidence rankings, evaluate thresholds transferred from calibration, and examine differences between the two camera directions.

The study contributes an evaluation of post-hoc selective retrieval on AG-ReID, with a supporting experiment on AG-ReID.v2. It compares five confidence rules and a score-only logistic ablation, quantifies the retrieval cost of reserving identities for calibration, and reports both pooled and direction-specific operating points. The margin gives the lowest area under the risk--coverage curve on AG-ReID. Learned scores accept more queries at some calibration targets, but their observed test risks differ. The analysis also examines the numerical behavior and assumptions of multiplicity-adjusted binomial bounds. These results concern confidence assessment for a fixed representation; they do not establish a new retrieval architecture or a distribution-free risk guarantee.

Section~\ref{sec:related} reviews the relevant literature. Section~\ref{sec:methods} defines the data, training partitions, confidence rules, and evaluation procedure. Section~\ref{sec:results} presents the results, followed by discussion and limitations.

\section{Related Work}
\label{sec:related}

\subsection{Aerial--Ground Person Re-Identification}

A re-identification model embeds a query crop and ranks gallery images by feature similarity. Market-1501 helped establish evaluation by Rank-1 accuracy and mAP \citep{zheng2015market}. Common training components include identity classification with label smoothing, batch-hard triplet loss \citep{hermans2017triplet}, a stride-one final residual stage, and a batch-normalization neck, as in the Bag-of-Tricks baseline \citep{luo2019botricks}. OSNet uses multi-scale feature learning in a lightweight architecture \citep{zhou2019osnet}. These approaches primarily improve the retrieval ranking; an abstention rule requires a separate assessment of prediction reliability.

AG-ReID introduced retrieval between UAV and CCTV images, with 388 identities and 15 identity-level attributes \citep{nguyen2023agreid}. AG-ReID.v2 expands the dataset to 1{,}615 identities and adds a wearable camera \citep{nguyen2024agreidv2}. SeCap combines adaptive prompts with local feature refinement to address viewpoint differences \citep{wang2025secap}. Related studies investigate aerial--ground video retrieval, view-invariant representations, and unsupervised aerial or cross-platform retrieval \citep{nguyen2025agvpreid,khalid2025vif,khaldi2024aerial,mei2025drones}. Their principal evaluation concerns retrieval accuracy rather than calibration of a post-hoc rejection threshold.

The dataset audit reported in Section~\ref{sec:data} identifies two constraints on comparison. The local AG-ReID query and gallery counts differ from the published protocol descriptions. In addition, the reported identity-string overlap between AG-ReID and AG-ReID.v2 prevents treating cross-release evaluation as an independent external validation without an overlap-controlled split. We therefore report the exact evaluated counts and train a separate model for each release.

\subsection{Confidence and Uncertainty in Person Re-Identification}

Uncertainty estimation has also been incorporated into representation learning. DistributionNet models feature uncertainty to reduce the influence of noisy or ambiguous training examples \citep{yu2019distributionnet}. Dou et al.\ jointly learn data and model uncertainty for reliability-aware person retrieval, including rejection of unreliable probes \citep{dou2022ual}. Their reliability estimates are learned together with the representation.

Failure-prediction methods can learn confidence alongside a recognition model \citep{corbiere2019failure}. Here, the backbone is frozen before confidence fitting. The predictors use retrieval-score features and query-crop measurements, and threshold selection uses a further disjoint group of training identity strings. This design isolates the contribution of post-hoc confidence estimation on a fixed aerial--ground retriever.

\subsection{Selective Prediction}

Chow formalized the trade-off between recognition error and rejection \citep{chow1970reject}. Selective classification extends this framework to learned predictors and evaluates the relationship between coverage and selective risk \citep{elyaniv2010selective,geifman2017selective,franc2023reject}. Post-hoc confidence estimators can be compared without changing the underlying classifier \citep{cattelan2024posthoc}. The area under the risk--coverage curve (AURC) summarizes performance across thresholds, although its interpretation depends on the risk definition and estimator \citep{zhou2025aurc,traub2024selective}. A single operating point provides complementary information because two curves can cross and a threshold transferred from calibration need not achieve its target on test data.

The closed-set retrieval protocol used here is not open-set recognition. Every official test query has at least one positive gallery image. Abstention withholds the top identity when the score list is ambiguous. It does not test whether the system can detect an identity that is missing from the gallery.

\subsection{Calibration and Statistical Risk Control}

Confidence ranking and probability calibration are distinct properties. A margin can separate correct from incorrect predictions without representing a probability of correctness. Expected calibration error (ECE) measures binned probability--accuracy discrepancies; the Brier score measures the overall quality of probability predictions and is not a pure calibration measure \citep{guo2017calibration,popordanoska2024calibration}. Binned ECE also depends on estimation choices \citep{chidambaram2024ece}. We therefore report both ranking metrics and probability diagnostics for the logistic model.

Statistical risk-control methods require assumptions that connect calibration observations to future predictions \citep{angelopoulos2022crc}. We examine a one-sided Clopper--Pearson binomial upper bound \citep{clopper1934binomial}, adjusted for the number of candidate thresholds. A Bonferroni correction addresses multiplicity only when the individual bounds are valid. Repeated queries from the same identity and candidate thresholds derived from the calibration scores require additional justification. Work on non-exchangeable conformal prediction and cluster-robust inference illustrates the importance of explicitly modeling dependence \citep{oliveira2024conformal,mackinnon2023cluster}. The present study reports the binomial calculation as a diagnostic and does not claim that these assumptions hold.

The experiments assess how post-hoc abstention behaves under the viewpoint and gallery differences of aerial--ground retrieval. The evaluation separates backbone training, confidence fitting, and threshold selection by official identity string, and distinguishes empirical calibration targets from observed test risk.

\section{Materials and Methods}
\label{sec:methods}

\subsection{Problem Formulation}
\label{sec:problem}

Let $q$ be a query crop and $\mathcal{G}_y$ the opposite-view gallery images assigned to identity $y$. With normalized embedding $f$, define
\begin{equation}
s_y(q)=\max_{x\in\mathcal{G}_y} f(q)^\top f(x),
\qquad \hat y(q)=\operatorname*{arg\,max}_{y}s_y(q).
\label{eq:identity}
\end{equation}
The ordered identity scores satisfy $s_1(q)\ge s_2(q)\ge\cdots$. Every evaluated query has at least one positive gallery image.

A confidence function $g(q)$ and threshold $\tau$ define acceptance $A_\tau(q)=\mathbf{1}\{g(q)\ge\tau\}$. For $N$ labeled queries, with error indicator $\ell_i=\mathbf{1}\{\hat y(q_i)\ne y_i\}$, empirical coverage and selective risk are
\begin{equation}
\widehat C(\tau)=\frac{1}{N}\sum_{i=1}^{N} A_\tau(q_i),
\qquad
\widehat R(\tau)=\frac{\sum_{i=1}^{N} A_\tau(q_i)\ell_i}{\sum_{i=1}^{N} A_\tau(q_i)}.
\label{eq:risk}
\end{equation}
Selective risk is undefined when no query is accepted. Full-coverage Rank-1, Rank-5, and mAP characterize retrieval before abstention.

For each target $\alpha\in\{0.01,0.05,0.10\}$, calibration selects the highest-coverage candidate threshold whose empirical selective risk is at most $\alpha$. This constrains the observed calibration error, not the future error rate.

\subsection{Dataset and Official Protocols}
\label{sec:data}

The main experiments use the local AG-ReID release \citep{nguyen2023agreid}. Filenames in the five image folders follow the structure \texttt{P}$\ldots$\texttt{T}$\ldots$\texttt{A}$\ldots$\texttt{C}$\ldots$\texttt{F}$\ldots$\texttt{.jpg}. Evaluation uses the identity string preceding the camera token, including the person, session, and altitude tokens. The reported audit finds 199 training and 189 test identity strings with no intersection. Throughout this paper, disjoint identities means disjoint evaluation strings, unless physical persons are explicitly discussed.

The \texttt{P} token alone is not the evaluation identity. The dataset documentation defines it as a person identifier within the current video \citep{nguyen2023github}. The local audit reports 265 distinct \texttt{P} codes; 94 occur in multiple identity strings and 47 at multiple altitude tokens. Fifty-four codes occur in both official splits, covering 70 training and 61 test strings, usually with different session tokens. Because the documented code is video-local, this reuse does not establish person overlap across splits. Conversely, string disjointness alone does not establish disjoint physical persons. Resolving that question requires a cross-session identity mapping.

Table~\ref{tab:counts} compares the reported local counts with the dataset descriptions. The five folders contain 23{,}940 files and 23{,}936 unique filenames; four CCTV query filenames also occur in the CCTV gallery, which is not paired with those queries in the evaluated protocols. The preprint abstract reports 21{,}983 images, whereas its main text reports 21{,}893. Its stated total of 2{,}033 queries also differs from the sum of its aerial and ground counts, $1{,}701+962=2{,}663$ \citep{nguyen2023agreid}. The local copy contains 1{,}071 aerial queries and 3{,}149 CCTV gallery images, compared with 1{,}701 and 3{,}331 in the public protocol note \citep{nguyen2023github}. Training and aerial-gallery counts match the preprint, as does the CCTV-query count. Training plus both local galleries totals 21{,}907 images. Thus, excluding query folders does not reconcile the published totals. Results below refer to the stated local file counts and are not presented as a reproduction of the published 1{,}701-query protocol.

\begin{table}[htbp]
\centering
\caption{Image counts in the AG-ReID copy used here, and the counts stated for the same dataset. A dash means the source does not state that cell. The preprint's own query statements are not arithmetically consistent.\label{tab:counts}}
\researchtablestyle
\begin{tabularx}{\linewidth}{lCCCCC}
\toprule
\rowcolor{tableNavy}
\tcell{Source} & \tcell{Train} & \tcell{Aerial queries} & \tcell{CCTV queries} & \tcell{Aerial gallery} & \tcell{CCTV gallery}\\
\midrule
\rowcolor{tableTint}
This release & 11{,}554 & 1{,}071 & 962 & 7{,}204 & 3{,}149\\
Preprint, Section V-A & 11{,}554 & 1{,}701 & 962 & 7{,}204 & 3{,}255\\
\rowcolor{tableTint}
Public protocol note & --- & 1{,}701 & 962 & 7{,}204 & 3{,}331\\
\bottomrule
\end{tabularx}
\end{table}

The two evaluation directions are aerial queries against the CCTV gallery and CCTV queries against the aerial gallery. Every evaluated test query has a positive gallery image. Crop measurements use the original pixels; network inputs are resized to $256\times128$.

AG-ReID.v2 provides a supporting experiment with a separately trained ResNet-50. The reported local audit matches the release's published image and identity totals \citep{nguyen2024agreidv2}. The experiment is specified below and evaluated in Section~\ref{sec:v2}. The reported overlap of all AG-ReID identity strings with AG-ReID.v2, including across official split boundaries, precludes interpreting this comparison as external validation of the AG-ReID model.

\subsection{Identity-Disjoint Partition}
\label{sec:split}

The 199 official AG-ReID training identity strings are partitioned once using seed 2026: 139 for backbone training, 30 for confidence fitting, and 30 for threshold calibration (Table~\ref{tab:partition}). These groups are mutually disjoint. The official test strings are excluded from all three roles.

After training on the 139 fit identities, the backbone is frozen. Retrieval on the confidence split supplies correctness labels for fitting the logistic models. The calibration split supplies threshold-selection data. In each internal split, the opposite-view gallery contains the 139 fit identities as distractors and that split's own 30 identities. Up to eight images per identity and direction are sampled as queries using seed 2026. The confidence and calibration sets contain 454 and 440 queries, respectively. Calibration therefore includes an average of 14.7 queries per identity and at most 16. Test evaluation uses all 2{,}033 queries and the official test galleries, containing 189 identities.

\begin{table}[htbp]
\centering
\caption{Identity-string partition. The first three rows divide the 199 official training identities. The test row is the official test set and is not used to fit a score or a threshold.\label{tab:partition}}
\researchtablestyle
\begin{tabularx}{\linewidth}{lCCC}
\toprule
\rowcolor{tableNavy}
\tcell{Role} & \tcell{Identity strings} & \tcell{Queries} & \tcell{Gallery identities}\\
\midrule
\rowcolor{tableTint}
Fit the backbone & 139 & --- & ---\\
Fit the confidence model & 30 & 454 & 169\\
\rowcolor{tableTint}
Choose the threshold & 30 & 440 & 169\\
\midrule
Official test & 189 & 2{,}033 & 189\\
\bottomrule
\end{tabularx}
\end{table}

Thresholds transfer between different gallery compositions: the internal galleries contain 169 identities, including training distractors, whereas the test galleries contain 189 test identities. Differences in distractor identity and gallery size can change maxima, margins, and entropy. Pooled agreement between calibration and test risk would not establish that this shift is negligible in each direction.

Under the frozen model, top-1 accuracy is 0.722 on the confidence split, 0.668 on calibration, and 0.678 on test. Thus, the confidence model is fitted to a split with higher retrieval accuracy than either evaluation split.

\subsection{Backbone and Training}
\label{sec:backbone}

The feature extractor is ResNet-50, initialized from ImageNet, with the last residual stage at stride one, global average pooling, and a batch-normalization neck whose bias is frozen \citep{he2016resnet,luo2019botricks}. The classifier is a bias-free linear layer on the neck feature. Training uses identity cross-entropy with label smoothing 0.1 and a batch-hard triplet loss with margin 0.3 on the features before the neck \citep{hermans2017triplet}. Each batch has eight identities and four images. Inputs are resized to $256\times128$, flipped at random, padded by 10 pixels, cropped back to $256\times128$, normalized with ImageNet statistics, and erased at random with probability 0.5. The optimizer is AdamW with learning rate $3\times10^{-4}$ and weight decay $5\times10^{-4}$. The rate warms linearly over five epochs from a factor of 0.1 and then follows a cosine schedule for the remaining epochs. Training runs for 80 epochs. The last epoch is the evaluated checkpoint. No earlier epoch is selected on the test set or on the confidence split. At test time the embedding is the $\ell_2$-normalized neck feature.

Two AG-ReID checkpoints use the same training procedure and seed. The 139-identity checkpoint supplies every selective result in Section~\ref{sec:results}. A 199-identity checkpoint serves only as a full-coverage retrieval reference. It does not retain the held-out training identities required by the abstention protocol, so it is not used for confidence fitting or threshold selection.

Image-level Rank-1, Rank-5, and mAP use the ranked gallery images. A gallery image with the query's filename is excluded; this case does not arise in the two cross-view test protocols. Identity rank is the position of the true identity in the ordered identity-score list. It differs from image rank because multiple highly ranked images may belong to the same identity.

\subsection{Retrieval Confidence}
\label{sec:scores}

Let $H(q)$ be the entropy of a softmax over the top five identity scores. The softmax is computed after subtracting the maximum for numerical stability. The retrieval-score features are
\begin{equation}
\mathbf{r}(q)=\big[s_1(q),\; s_1(q)-s_2(q),\; -H(q)\big].
\label{eq:scores}
\end{equation}
The top score measures similarity to the nearest identity, whereas the margin measures separation from the closest competing identity. Negative entropy summarizes concentration among the five leading identities. These features are correlated, so their regression coefficients should not be interpreted as independent causal effects.

The quality block is computed on the original crop, before the resize used by the network:
\begin{equation}
\mathbf{v}(q)=\big[\log a(q),\; \lambda(q),\; \mu(q),\; \sigma(q)\big],
\label{eq:quality}
\end{equation}
where $a(q)$ is the area in pixels, $\lambda(q)$ is the variance of a discrete Laplacian, and $\mu(q)$ and $\sigma(q)$ are the mean and standard deviation of luminance. No occlusion mask is available. An occlusion coordinate is omitted rather than filled with a constant.

Five rules were fixed before the test evaluation.

\begin{itemize}
\item E1 uses $s_1$ only.
\item E2 uses the margin $s_1-s_2$.
\item E3 is a logistic regression on the four quality coordinates.
\item E4 is an unweighted mean of the standardized score coordinates, log area, and sharpness. Luminance is left out of that average because its useful direction is not known before fitting.
\item E5 is a logistic regression on all seven coordinates.
\end{itemize}

A score-only logistic model using $\mathbf{r}(q)$ was added after evaluating the five primary rules. It uses the same confidence split, regularization, and threshold-selection procedure as E5. This exploratory ablation tests the incremental contribution of crop measurements; it is not part of the original five-rule comparison.

All logistic models use $\ell_2$ regularization with inverse regularization strength $C=1$ and predict whether the top identity is correct. Feature standardization is estimated on the confidence split and applied unchanged to calibration and test data, including the unweighted fusion. Reported coefficients refer to standardized features.

\subsection{Calibration-Guided Abstention}
\label{sec:threshold}

For each confidence rule, the candidate set consists of the unique empirical quantiles of its calibration scores at 101 equally spaced probabilities, including the endpoints. Each reported grid contains 101 distinct thresholds. All queries tied at a threshold are accepted by the $g(q)\ge\tau$ rule. For each target, the selected feasible threshold maximizes calibration coverage. If no nonempty accepted set is feasible, the rule abstains on all queries.

The primary analysis pools the two calibration directions to choose one threshold per rule and target. A secondary analysis constructs and applies a separate threshold for each direction. This analysis was motivated by the direction gap observed in the pooled test results. Its thresholds use calibration data only, but the decision to investigate them was made after test inspection.

\begin{figure}[htbp]
\centering
\includegraphics[width=\linewidth]{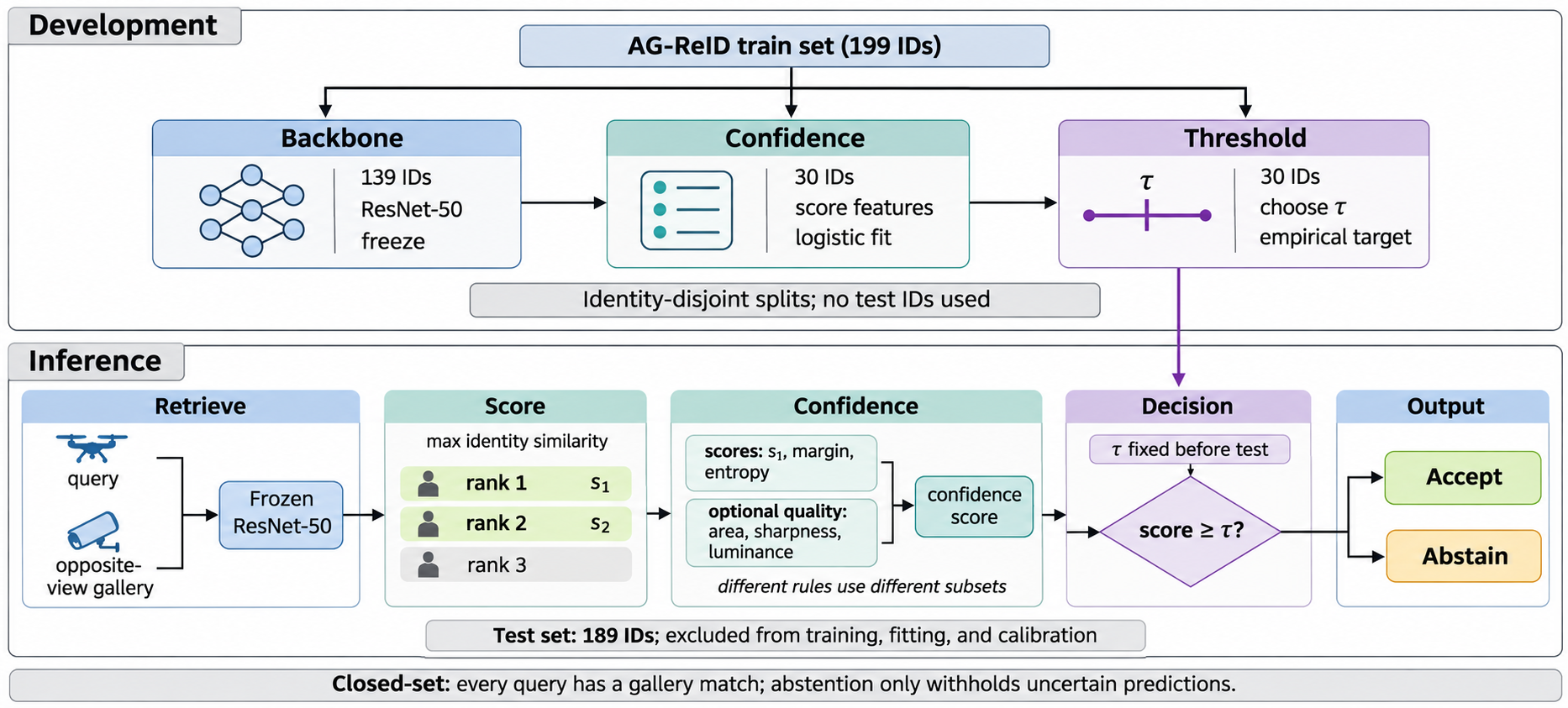}
\caption{AG-ReID development and evaluation protocol. The 199 training identity strings are partitioned into backbone, confidence, and calibration roles. Each internal retrieval gallery contains the split's identities and the 139 backbone-training identities as distractors. The official test set is excluded from all parameter and threshold fitting.\label{fig:framework}}
\end{figure}

Figure~\ref{fig:framework} distinguishes model development from test-time inference. The backbone and fitted confidence parameters are frozen before threshold selection; test labels are not used to fit these parameters or the thresholds. The score-only ablation and direction-specific calibration remain exploratory analyses because they were introduced after the primary evaluation.

\subsection{Statistical Risk Assessment}
\label{sec:bound}

For diagnostic purposes, the empirical calibration risk is compared with a one-sided Clopper--Pearson upper bound. For a given confidence rule, let $e$ be the number of errors among $n$ accepted calibration predictions and $K$ the number of candidate thresholds. The calculation is
\begin{equation}
U(e,n)=B^{-1}\!\left(1-\frac{\delta}{K};\, e+1,\, n-e\right),
\label{eq:cp}
\end{equation}
with $\delta=0.05$ and $B^{-1}$ the beta quantile. We set $U=1$ when $n=0$ or $e=n$; otherwise Equation~\eqref{eq:cp} applies. A target passes the numerical check if some candidate has $U\le\alpha$. With zero errors, $U(0,n)=1-(\delta/K)^{1/n}$. For $K=101$, the minimum accepted counts needed to satisfy the numerical check are 758, 149, and 73 for targets of 1\%, 5\%, and 10\%, respectively.

For a fixed acceptance rule and independent, identically distributed trials, the Clopper--Pearson construction bounds a binomial error probability. Simultaneous validity over a fixed finite family can then be obtained by Bonferroni correction. Here, queries are repeated images of 30 identities, and the threshold grid is derived from the same calibration scores used to evaluate it. The fixed-rule binomial argument does not establish validity for this data-dependent procedure. The correction is also within each score's threshold grid, not across all compared confidence rules. Accordingly, $U$ is reported as a nominal binomial diagnostic, not a finite-sample guarantee. Identity-grouped test bootstrap intervals describe a different uncertainty source and do not validate this bound.

\subsection{AG-ReID.v2 Supporting Experiment}
\label{sec:v2methods}

The 807 official AG-ReID.v2 training identity strings are divided into 567 for backbone training, 120 for confidence fitting, and 120 for threshold selection, using seed 2026. A separate ResNet-50 uses the same 80-epoch training procedure. Its final checkpoint is evaluated on aerial-to-CCTV, aerial-to-wearable, CCTV-to-aerial, and wearable-to-aerial retrieval. The pooled calibration set contains 2{,}406 queries from 120 identities; the four test protocols contain 8{,}716 query--gallery evaluations. Aerial images can contribute to more than one protocol, so this total should not be interpreted as a count of independent images. The official test identity strings are excluded from model fitting and threshold selection.

\subsection{Metrics}
\label{sec:metrics}

The area under the receiver operating characteristic curve (AUROC) measures discrimination between correct and incorrect top-identity predictions, treating correctness as the positive class. Risk--coverage curves order queries by decreasing confidence, and AURC is computed by trapezoidal integration of the resulting empirical curve. Lower AURC is better. These curves are retrospective test diagnostics; operational thresholds are selected only on calibration data. ECE uses 15 equal-width probability bins on $[0,1]$, omitting empty bins. The Brier score is the mean squared error between predicted probability and binary correctness.

For the principal 5\% operating points, percentile bootstrap intervals are obtained by resampling the 189 test identity strings with replacement 2{,}000 times while holding the fitted confidence model and threshold fixed. Each sampled identity contributes its queries to the resampled estimates. These intervals address variation across identity strings, conditional on model fitting and calibration. They do not capture training-seed variation or threshold-selection uncertainty, and they do not account for residual dependence between different strings from the same person or recording.

\section{Results}
\label{sec:results}

\subsection{Full-Coverage Retrieval}
\label{sec:retrieval}

The full-training reference achieves Rank-1/mAP of 0.726/0.608 for aerial-to-ground retrieval and 0.737/0.634 for ground-to-aerial retrieval (Table~\ref{tab:retrieval}). The 139-identity abstention model achieves 0.681/0.545 and 0.675/0.561, respectively. The reported Rank-1 reductions are approximately 4.6 and 6.2 percentage points, with mAP reductions of 0.063 and 0.073. These single-seed differences quantify the cost of the held-out partition for this training procedure. They do not establish the best attainable retrieval accuracy, and the local protocol discrepancy prevents a direct leaderboard comparison.

\begin{table}[htbp]
\centering
\caption{Full-coverage AG-ReID retrieval. Both checkpoints use ResNet-50, seed 2026, and the final epoch. Rank-1 and Rank-5 are image-level. Only the 139-identity model is used for abstention.\label{tab:retrieval}}
\researchtablestyle
\begin{tabularx}{\linewidth}{llCCCC}
\toprule
\rowcolor{tableNavy}
\tcell{Training identities} & \tcell{Direction} & \tcell{Queries} & \tcell{Rank-1} & \tcell{Rank-5} & \tcell{mAP}\\
\midrule
\rowcolor{tableTint}
199, retrieval reference & Aerial $\rightarrow$ ground & 1{,}071 & 0.726 & 0.824 & 0.608\\
199, retrieval reference & Ground $\rightarrow$ aerial & 962 & 0.737 & 0.830 & 0.634\\
\rowcolor{tableTint}
139, abstention model & Aerial $\rightarrow$ ground & 1{,}071 & 0.681 & 0.777 & 0.545\\
139, abstention model & Ground $\rightarrow$ aerial & 962 & 0.675 & 0.782 & 0.561\\
\bottomrule
\end{tabularx}
\end{table}

\begin{figure}[htbp]
\centering
\includegraphics[width=0.64\linewidth]{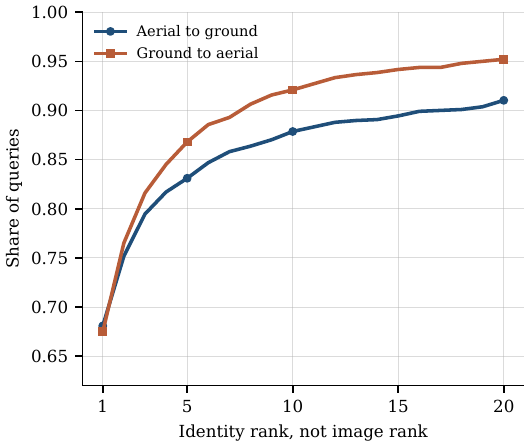}
\caption{Share of test queries whose true identity is at or above a given identity rank, for the 139-identity model. This curve is not image Rank-$k$. Ground-to-aerial errors move into the top of the identity list faster than aerial-to-ground errors.\label{fig:cmc}}
\end{figure}

Image-level Rank-1 equals identity-level top-1 accuracy under maximum-similarity aggregation. Rank-5 differs: the true identity lies among the top five identity scores for 0.831 of aerial and 0.868 of CCTV queries, compared with image Rank-5 values of 0.777 and 0.782. Identity top-10 accuracy is 0.879 and 0.921 (Figure~\ref{fig:cmc}). Multiple images of an incorrect identity can occupy the leading image ranks.

The lower mAP values indicate that retrieving one positive image is easier than ranking all positive images above distractors. Among incorrect ground-to-aerial predictions, the median true-identity rank is 4 and 0.594 have the true identity at ranks 2--5. The corresponding aerial-to-ground values are 6 and 0.471. Abstention can withhold these errors but cannot improve the underlying ranking.

\subsection{Confidence Indicators}
\label{sec:indicators}

Table~\ref{tab:features} ranks the seven coordinates by test-set AUROC for correctness. The AUROC is computed on the 2{,}033 test queries. The logistic coefficients are fit on the 454 confidence queries and are coefficients of standardized features. Negative entropy has the highest univariate AUROC, 0.875, followed by the margin at 0.863 and the top score at 0.821. The four quality coordinates lie between 0.481 and 0.546.

The negative coefficient on the negative-entropy feature occurs alongside substantial score correlations. On test queries, the top score correlates 0.716 with the margin and 0.778 with negative entropy; the margin correlates 0.858 with negative entropy. Such correlation can produce coefficient signs that differ from univariate associations. It does not, by itself, identify the cause of the fitted sign. In the score-only logistic ablation, standardized coefficients are 0.81, 0.78, and $-0.76$ in the order of Equation~\eqref{eq:scores}; the sign therefore persists without crop measurements.

\begin{table}[htbp]
\centering
\caption{Test-set AUROC of each coordinate for correctness of the top identity, and the standardized coefficient in the seven-feature logistic model fit on the confidence split. Correlated score features do not have separately interpretable coefficients.\label{tab:features}}
\researchtablestyle
\begin{tabularx}{\linewidth}{lCC}
\toprule
\rowcolor{tableNavy}
\tcell{Coordinate} & \tcell{Test AUROC} & \tcell{Standardized coefficient}\\
\midrule
\rowcolor{tableTint}
Negative entropy of the top five identities & 0.875 & $-0.75$\\
Margin $s_1-s_2$ & 0.863 & $0.83$\\
\rowcolor{tableTint}
Top identity score $s_1$ & 0.821 & $0.78$\\
Log crop area & 0.546 & $0.09$\\
\rowcolor{tableTint}
Luminance standard deviation & 0.507 & $0.11$\\
Luminance mean & 0.488 & $0.04$\\
\rowcolor{tableTint}
Laplacian variance & 0.481 & $0.19$\\
\bottomrule
\end{tabularx}
\end{table}

\begin{figure}[htbp]
\centering
\includegraphics[width=\linewidth]{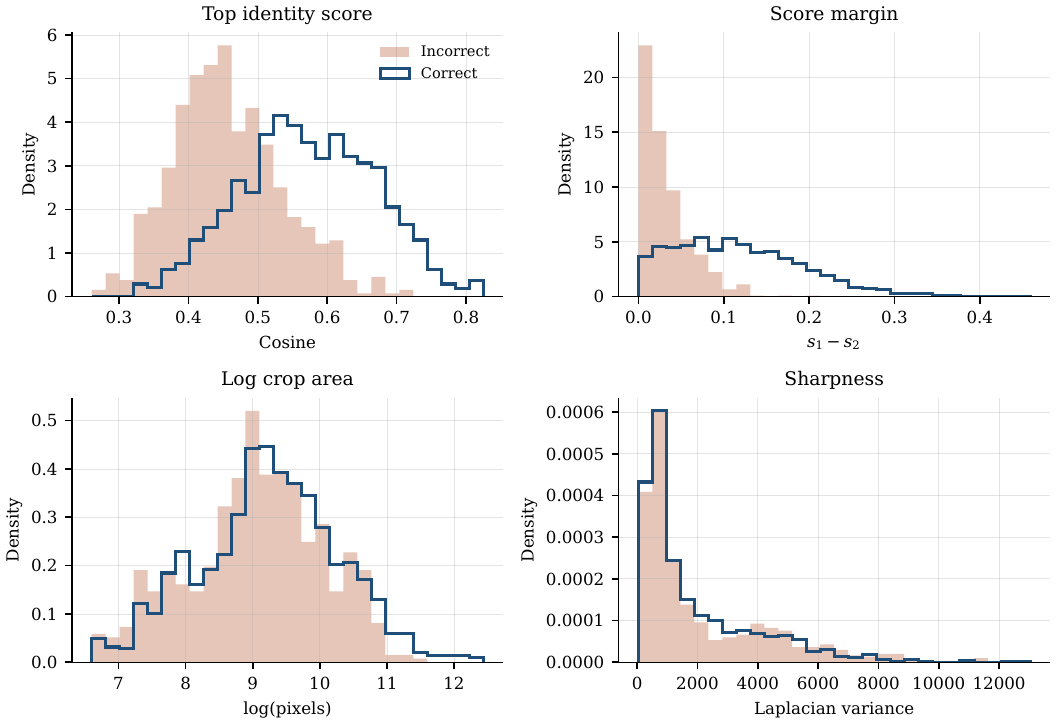}
\caption{Test-set histograms of four coordinates, split by whether the top identity is correct. Both classes use the same bins. The margin shifts the two densities apart. Log area and sharpness remain overlapped.\label{fig:signals}}
\end{figure}

Figure~\ref{fig:signals} displays class-conditional histograms for four features. Incorrect predictions concentrate at small margins, whereas correct and incorrect predictions overlap substantially in log area and Laplacian variance. Together with the AUROCs, this indicates weak marginal discrimination by the crop measurements on this test set. It does not rule out conditional associations within particular query subsets.

\subsection{Query Size and Altitude Code}
\label{sec:strata}

\begin{figure}[htbp]
\centering
\includegraphics[width=0.64\linewidth]{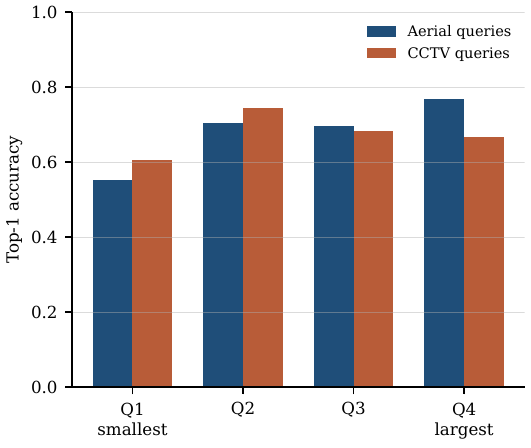}
\caption{Top-1 accuracy by area quartile of the query crop. Quartiles are computed inside each direction. Aerial accuracy is higher in the largest than in the smallest quartile. CCTV accuracy peaks in the second quartile.\label{fig:area}}
\end{figure}

Accuracy varies with query area and altitude code (Figure~\ref{fig:area}; Table~\ref{tab:strata}). Aerial top-1 accuracy is 0.552 in the smallest area quartile and 0.769 in the largest, with median areas of approximately $6.8\times10^3$ and $3.7\times10^4$ pixels. The intermediate values, 0.705 and 0.697, show that the quartile pattern is not strictly monotonic. For CCTV, accuracy is lowest in the smallest quartile (0.605), peaks in the second (0.744), and is 0.667 in the largest. These direction-dependent associations help explain the weak pooled discrimination of log area (AUROC 0.546).

The altitude token belongs to the identity string and does not describe the height of the CCTV camera. Aerial top-1 accuracy is 0.726, 0.640, and 0.668 for A0, A1, and A2; the corresponding CCTV values are 0.705, 0.687, and 0.633. A0 has the highest accuracy in both directions. These descriptive differences may also reflect identity and session composition and do not establish a causal effect of altitude.

\begin{table}[htbp]
\centering
\caption{Top-1 accuracy of the 139-identity model by query-area quartile and by the altitude token in the identity string.\label{tab:strata}}
\researchtablestyle
\begin{tabularx}{\linewidth}{lCCCC}
\toprule
\rowcolor{tableNavy}
\tcell{Slice} & \tcell{Aerial $n$} & \tcell{Aerial accuracy} & \tcell{CCTV $n$} & \tcell{CCTV accuracy}\\
\midrule
\rowcolor{tableTint}
Area Q1, smallest & 268 & 0.552 & 243 & 0.605\\
Area Q2 & 268 & 0.705 & 238 & 0.744\\
\rowcolor{tableTint}
Area Q3 & 267 & 0.697 & 241 & 0.685\\
Area Q4, largest & 268 & 0.769 & 240 & 0.667\\
\rowcolor{tableTint}
Altitude A0 & 387 & 0.726 & 349 & 0.705\\
Altitude A1 & 314 & 0.640 & 275 & 0.687\\
\rowcolor{tableTint}
Altitude A2 & 370 & 0.668 & 338 & 0.633\\
\bottomrule
\end{tabularx}
\end{table}

\begin{figure}[!htbp]
\centering
\includegraphics[width=0.78\linewidth]{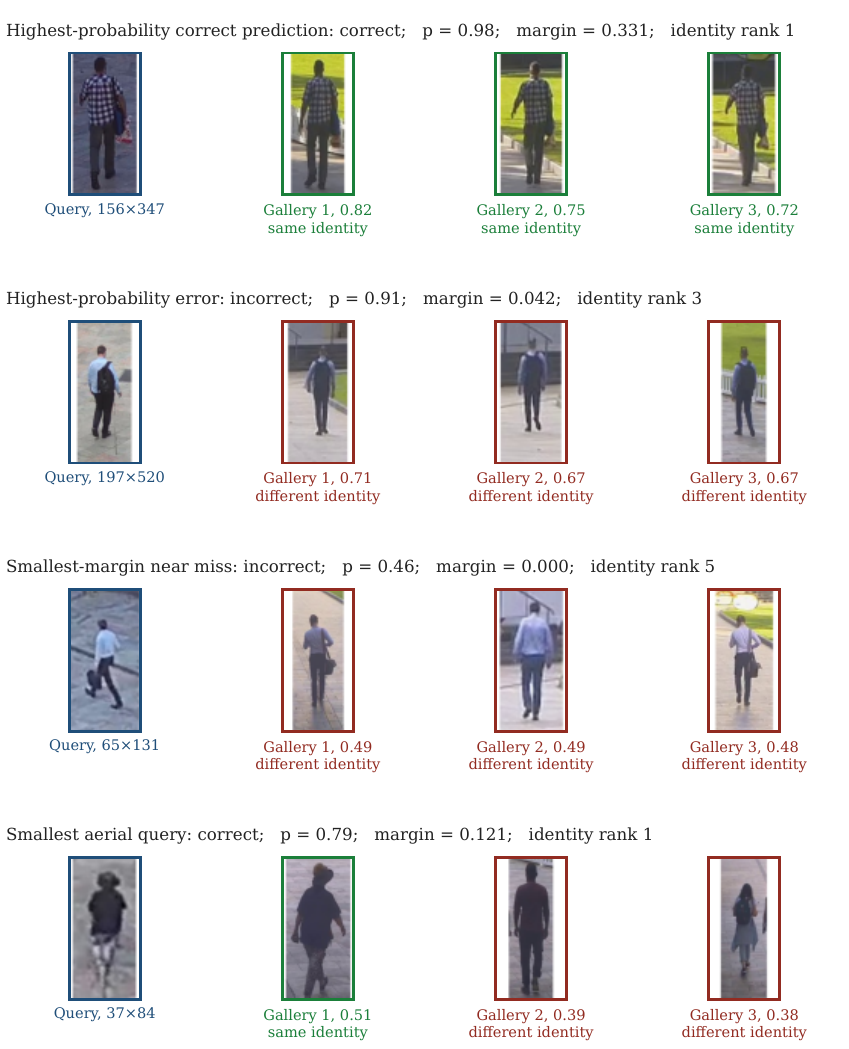}
\caption{Four aerial-to-ground queries selected by rule from the 139-identity model. Columns are the query and the three nearest gallery images. Green marks the true identity and red marks a different identity. The high-probability error shares a session token with the predicted identity. The smallest crop is correct.\label{fig:cases}}
\end{figure}

Figure~\ref{fig:cases} illustrates four aerial queries selected by explicit rules: the highest learned probability among correct predictions, the highest among errors, the smallest margin among errors whose true identity is in the top five, and the smallest crop. The highest-probability error has probability 0.91, margin 0.042, and true-identity rank 3. Its three nearest images belong to an incorrect identity with a different \texttt{P} code but the same session token, \texttt{T02140}. This example shows that a high logistic probability can accompany an incorrect ranking. The smallest crop, $37\times84$ pixels, is correctly classified, illustrating that the aggregate association with crop size is not deterministic.

\subsection{Risk--Coverage Curves}
\label{sec:curves}

\begin{figure}[htbp]
\centering
\includegraphics[width=\linewidth]{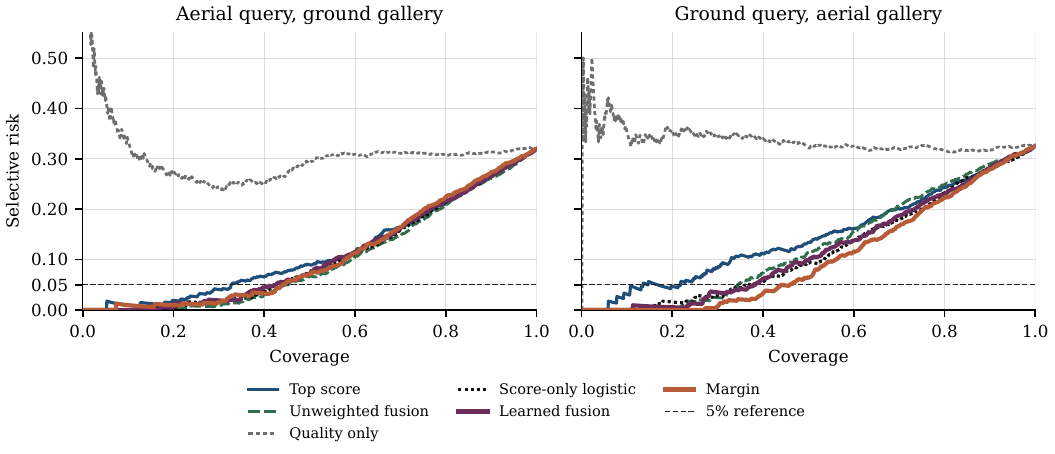}
\caption{Selective risk against coverage on the official test queries, from the highest score to the lowest. The score-only logistic uses the three retrieval-score coordinates. Learned fusion denotes the seven-feature logistic model, which adds the four crop measurements. The dashed line is a 5\% reference, not a certified bound. Both panels use the same axes.\label{fig:risk}}
\end{figure}

Figure~\ref{fig:risk} reports test selective risk as progressively less confident queries are accepted. Test labels determine these diagnostic curves, whereas the transferred operating points below use thresholds selected on calibration. The dashed 5\% line is a reference target.

Quality-only confidence has pooled AURC 0.320. The remaining values are 0.106 for the margin, 0.111 for score-only logistic regression, 0.113 for unweighted fusion, 0.113 for seven-feature logistic regression, and 0.129 for the top score. Thus, the margin has the lowest observed pooled AURC among the evaluated rules. The seven-feature model does not improve on the score-only ablation by this metric. The small difference between their areas is descriptive; no paired uncertainty interval for that difference is reported.

\subsection{Empirical Operating Points}
\label{sec:operating}

Table~\ref{tab:selective} reports thresholds selected on the 440 calibration queries and applied to all 2{,}033 test queries. A common calibration target does not imply equal test risk, so coverage differences at these thresholds are not risk-matched performance comparisons.

At the 5\% target, the margin and top score each accept 459 test queries but make 3 and 18 errors, respectively. Seven-feature logistic regression accepts 828 with 46 errors (risk 0.056); score-only logistic regression accepts 918 with 60 errors (0.065). Quality-only confidence accepts 75 with 33 errors (0.440), indicating poor transfer at this operating point. Of the full model's 655 errors and 1{,}378 correct predictions, the margin rejects 652 errors and 922 correct predictions. The seven-feature model rejects 609 errors and 596 correct predictions. Choosing between them therefore requires an explicit trade-off between errors and abstention.

\begin{table}[htbp]
\centering
\caption{Pooled threshold at a 5\% empirical calibration target, chosen on 440 calibration queries and applied to 2{,}033 test queries. AURC is computed on the test scores and does not use the threshold. The score-only logistic is the ablation of the seven-feature model.\label{tab:selective}}
\researchtablestyle
\begin{tabularx}{\linewidth}{lCCCCC}
\toprule
\rowcolor{tableNavy}
\tcell{Confidence} & \tcell{AURC} & \tcell{Coverage} & \tcell{Selective risk} & \tcell{Accepted} & \tcell{Errors}\\
\midrule
\rowcolor{tableTint}
Top score & 0.129 & 0.226 & 0.039 & 459 & 18\\
Margin & 0.106 & 0.226 & 0.007 & 459 & 3\\
\rowcolor{tableTint}
Quality only & 0.320 & 0.037 & 0.440 & 75 & 33\\
Unweighted fusion & 0.113 & 0.218 & 0.005 & 443 & 2\\
\rowcolor{tableTint}
Score-only logistic & 0.111 & 0.452 & 0.065 & 918 & 60\\
Seven-feature logistic & 0.113 & 0.407 & 0.056 & 828 & 46\\
\bottomrule
\end{tabularx}
\end{table}

Table~\ref{tab:other} reports the pooled 1\% and 10\% targets for the five score-based rules. At 1\%, the margin accepts 71 queries without error, whereas the seven-feature model accepts 268 with one error. At 10\%, the top-score and seven-feature risks are both 0.109, while the margin risk is 0.031. These differences show that the calibration target does not determine a common test operating point. The zero-error cells are finite-sample observations and should not be interpreted as zero population risk.

\begin{table}[htbp]
\centering
\caption{Pooled thresholds at the 1\% and 10\% empirical calibration targets. Parentheses show errors/accepted queries on the test set. Quality-only confidence is not included in this table.\label{tab:other}}
\researchtablestyle
\begin{tabularx}{\linewidth}{lCCCC}
\toprule
\rowcolor{tableNavy}
\tcell{Confidence} & \tcell{1\% coverage} & \tcell{1\% risk (errors/accepted)} & \tcell{10\% coverage} & \tcell{10\% risk (errors/accepted)}\\
\midrule
\rowcolor{tableTint}
Top score & 0.005 & 0.000 (0/11) & 0.509 & 0.109 (113/1{,}034)\\
Margin & 0.035 & 0.000 (0/71) & 0.396 & 0.031 (25/805)\\
\rowcolor{tableTint}
Unweighted fusion & 0.050 & 0.000 (0/102) & 0.440 & 0.067 (60/894)\\
Score-only logistic & 0.098 & 0.000 (0/199) & 0.566 & 0.108 (124/1{,}151)\\
\rowcolor{tableTint}
Seven-feature logistic & 0.132 & 0.004 (1/268) & 0.551 & 0.109 (122/1{,}121)\\
\bottomrule
\end{tabularx}
\end{table}

\subsection{Direction-Specific Behavior}
\label{sec:direction}

Table~\ref{tab:direction} compares pooled and direction-specific 5\% thresholds. Under the pooled seven-feature threshold, aerial-to-ground risk is 19/427 (0.044) and ground-to-aerial risk is 27/401 (0.067), compared with 46/828 (0.056) overall. Under the pooled margin threshold, all three errors are aerial-to-ground and none of the 222 accepted ground-to-aerial predictions is wrong.

The exploratory direction-specific seven-feature thresholds increase aerial-to-ground coverage from 0.399 to 0.458 and risk from 0.044 to 0.059. In the reverse direction, coverage decreases from 0.417 to 0.388 and risk from 0.067 to 0.054. The two risks become more similar, but only the ground-to-aerial risk moves closer to the 0.05 target. At the 10\% target, its risk decreases from 75/558 (0.134) with pooling to 52/498 (0.104) with separate calibration. These observations motivate reporting each direction; they do not demonstrate guaranteed or uniformly improved subgroup risk.

\begin{table}[htbp]
\centering
\caption{The 5\% target by direction; logistic denotes the seven-feature model. Pooled rows use one threshold estimated on both calibration directions. Separate rows estimate the threshold inside the matching calibration direction. The separate analysis was added after the pooled gap was observed.\label{tab:direction}}
\researchtablestyle
\begin{tabularx}{\linewidth}{lCCCCC}
\toprule
\rowcolor{tableNavy}
\tcell{Threshold} & \tcell{Direction} & \tcell{Coverage} & \tcell{Risk} & \tcell{Accepted} & \tcell{Errors}\\
\midrule
\rowcolor{tableTint}
Pooled margin & Air $\rightarrow$ ground & 0.221 & 0.013 & 237 & 3\\
Pooled margin & Ground $\rightarrow$ air & 0.231 & 0.000 & 222 & 0\\
\rowcolor{tableTint}
Separate margin & Air $\rightarrow$ ground & 0.359 & 0.029 & 384 & 11\\
Separate margin & Ground $\rightarrow$ air & 0.192 & 0.000 & 185 & 0\\
\rowcolor{tableTint}
Pooled logistic & Air $\rightarrow$ ground & 0.399 & 0.044 & 427 & 19\\
Pooled logistic & Ground $\rightarrow$ air & 0.417 & 0.067 & 401 & 27\\
\rowcolor{tableTint}
Separate logistic & Air $\rightarrow$ ground & 0.458 & 0.059 & 490 & 29\\
Separate logistic & Ground $\rightarrow$ air & 0.388 & 0.054 & 373 & 20\\
\bottomrule
\end{tabularx}
\end{table}

\subsection{Probability Calibration and Nominal Risk Bounds}
\label{sec:certificate}

\begin{figure}[htbp]
\centering
\includegraphics[width=0.72\linewidth]{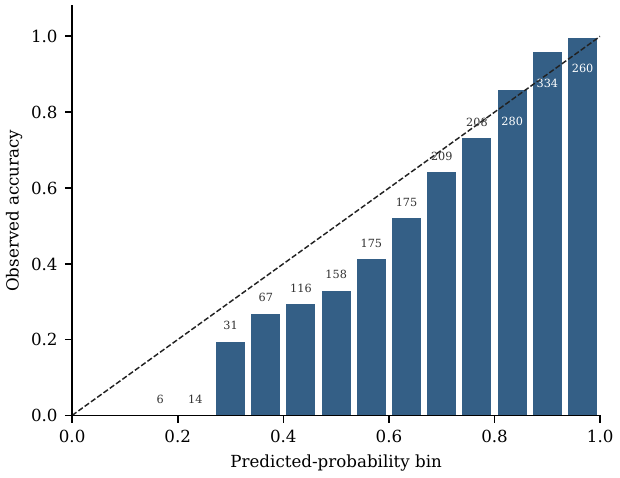}
\caption{Reliability of the seven-feature probability on the 2{,}033 pooled test queries, in 15 equal-width bins. Empty bins are omitted. Bar labels are counts and sum to 2{,}033. The dashed line is perfect calibration. Mid-range probabilities lie above the observed accuracy.\label{fig:reliability}}
\end{figure}

The seven-feature logistic output is interpreted as an estimated probability of correctness. Figure~\ref{fig:reliability} groups the 2{,}033 test queries into 15 equal-width bins. The first two bins are empty. The highest two occupied bins contain 334 and 260 queries and have observed accuracies of 0.958 and 0.996. In the middle of the range, predicted probabilities exceed observed accuracies: the bin centered near 0.57 contains 175 queries, with mean predicted probability 0.565 and accuracy 0.411. ECE is 0.079 and the Brier score is 0.156, with full-coverage accuracy 0.678. The output remains useful for ranking but should not be treated as a calibrated probability throughout its range.

\begin{figure}[htbp]
\centering
\includegraphics[width=0.64\linewidth]{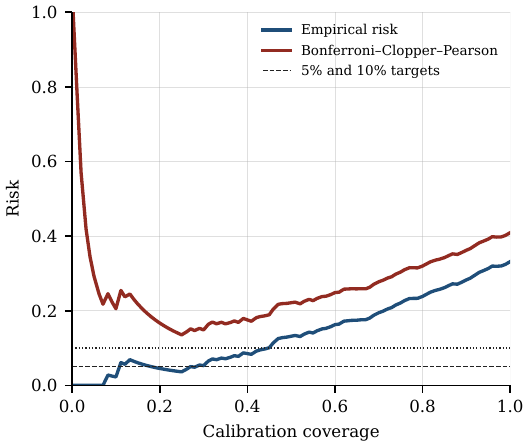}
\caption{Calibration split of the seven-feature score. The upper curve is the nominal Bonferroni-adjusted Clopper--Pearson calculation over the 101-point grid; its statistical assumptions are not established here. It stays above both the 5\% and 10\% targets. The empirical curve is the calibration error, not a test-set result.\label{fig:certificate}}
\end{figure}

Figure~\ref{fig:certificate} compares empirical calibration risk with the nominal bound for the seven-feature model. The minimum bound is 0.136, at 110 accepted queries with four errors. For the other four primary rules, the minimum bounds range from 0.159 to 0.315. The largest zero-error accepted set on the seven-feature grid contains 31 queries, below the required counts of 73 and 149 for the 10\% and 5\% numerical checks. The 1\% check requires 758 zero-error queries, exceeding the entire 440-query calibration set. No primary rule passes any of the three target checks on AG-ReID.

These numerical failures are separate from validity of the statistical model. The calibration queries are dependent within identity, and the thresholds are data-dependent. Even a nominal bound below the target would not resolve those issues. The reported calculation therefore provides a sensitivity diagnostic rather than a risk certificate.

Table~\ref{tab:bootstrap} reports identity-grouped percentile intervals at the fixed 5\% thresholds. The margin's coverage interval is 0.189--0.263 and its risk interval is 0.000--0.015. For the seven-feature model, the intervals are 0.362--0.455 and 0.037--0.080. The latter includes risks above and below 0.05. These intervals describe test-sample variability conditional on the fitted procedure; they do not account for selection of the threshold or provide a risk guarantee.

\begin{table}[htbp]
\centering
\caption{Identity-grouped percentile intervals for the pooled 5\% operating point. Test identities are resampled; the calibration threshold is fixed. The interval is the 2.5th to 97.5th percentile of 2{,}000 draws.\label{tab:bootstrap}}
\researchtablestyle
\begin{tabularx}{\linewidth}{lCC}
\toprule
\rowcolor{tableNavy}
\tcell{Confidence} & \tcell{Coverage interval} & \tcell{Selective-risk interval}\\
\midrule
\rowcolor{tableTint}
Margin & 0.189--0.263 & 0.000--0.015\\
Score-only logistic & 0.405--0.500 & 0.044--0.094\\
\rowcolor{tableTint}
Seven-feature logistic & 0.362--0.455 & 0.037--0.080\\
\bottomrule
\end{tabularx}
\end{table}

\subsection{AG-ReID.v2}
\label{sec:v2}

The independently trained AG-ReID.v2 checkpoint uses the partition and training procedure in Section~\ref{sec:v2methods}. Because the releases share identity strings, this is a supporting within-release experiment rather than an external test of the AG-ReID model.

Rank-1 accuracy is 0.676 for aerial-to-CCTV, 0.675 for aerial-to-wearable, 0.695 for CCTV-to-aerial, and 0.614 for wearable-to-aerial retrieval (Table~\ref{tab:v2ret}). All evaluated queries have a positive gallery image. Pooled top-1 accuracy across 8{,}716 protocol evaluations is 0.663.

\begin{table}[htbp]
\centering
\caption{Full-coverage retrieval of the AG-ReID.v2 ResNet-50 trained on 567 identities, seed 2026, last epoch. The four protocols are the official aerial, CCTV, and wearable splits.\label{tab:v2ret}}
\researchtablestyle
\begin{tabularx}{\linewidth}{lCCCC}
\toprule
\rowcolor{tableNavy}
\tcell{Protocol} & \tcell{Queries} & \tcell{Rank-1} & \tcell{Rank-5} & \tcell{mAP}\\
\midrule
\rowcolor{tableTint}
Aerial $\rightarrow$ CCTV & 2{,}356 & 0.676 & 0.786 & 0.554\\
Aerial $\rightarrow$ wearable & 2{,}209 & 0.675 & 0.800 & 0.545\\
\rowcolor{tableTint}
CCTV $\rightarrow$ aerial & 1{,}811 & 0.695 & 0.805 & 0.566\\
Wearable $\rightarrow$ aerial & 2{,}340 & 0.614 & 0.742 & 0.510\\
\bottomrule
\end{tabularx}
\end{table}

The margin has lower AURC than the seven-feature model in each protocol: 0.105 versus 0.107, 0.113 versus 0.118, 0.096 versus 0.097, and 0.143 versus 0.145, in the order of Table~\ref{tab:v2ret}. At the pooled 5\% target, the margin accepts 3{,}678 evaluations with 170 errors (coverage 0.422; risk 0.046). The seven-feature model accepts 3{,}525 with 154 errors (coverage 0.404; risk 0.044). Thus, its coverage advantage on AG-ReID does not recur on AG-ReID.v2. Quality-only confidence accepts no queries, so its risk is undefined. With 2{,}406 calibration queries, one seven-feature threshold has a nominal adjusted upper bound of 0.046. At that threshold, test coverage is 2{,}469/8{,}716 (0.283) and reported risk is 0.017. The numerical 5\% check passes, but dependence and data-dependent threshold selection still prevent a certified interpretation.

\section{Discussion}
\label{sec:discussion}

The results support confidence-based abstention as an additional decision layer for a frozen aerial--ground retriever. On AG-ReID, the identity-score margin achieves the lowest observed pooled AURC and accepts 459 queries with three errors at the 5\% calibration target. This low error rate comes with substantial abstention: 922 of the retriever's 1{,}378 correct predictions are also rejected. A deployment decision would therefore require the relative costs of an incorrect association, manual review, and delayed identification. Those costs and the effectiveness of human review were not measured here.

Learned confidence offers a different empirical operating point rather than a uniformly better trade-off. The seven-feature model accepts more AG-ReID queries at the 5\% target, with a higher observed risk. The score-only ablation obtains similar AURC and still greater coverage, suggesting that retrieval scores account for most of the measured benefit. The crop measurements have weak marginal discrimination, although the area analysis shows a direction-dependent association with accuracy. More expressive quality features or conditional models could behave differently.

The comparison changes on AG-ReID.v2: the margin retains a lower AURC in all four protocols and accepts more queries than the seven-feature model at the pooled 5\% target, with slightly higher risk. Thus, a coverage advantage for learned fusion is specific to the reported AG-ReID operating points. The shared identity strings between releases and the common backbone also limit the independence of this supporting evidence.

Pooled evaluation obscures directional variation. On AG-ReID, the pooled seven-feature threshold yields risks of 0.044 and 0.067 in the two directions. Exploratory separate thresholds yield 0.059 and 0.054, respectively. This narrows the observed gap but does not ensure that either direction meets the target. Moreover, calibration and test galleries differ in composition and number of identities, directly affecting the confidence features. Calibration should therefore be evaluated under the intended query and gallery conditions.

The nominal binomial calculation is informative about sample size but does not certify the selected operating points. No primary AG-ReID rule passes the numerical checks, whereas one AG-ReID.v2 threshold passes the 5\% check. Both experiments retain dependence within identity and candidate thresholds estimated from the calibration sample. A formal guarantee would require an explicitly justified sampling unit and a valid selection procedure. The reported identity-grouped test intervals address conditional sampling variability only.

\section{Limitations}
\label{sec:limits}

The experiments use one architecture and one random seed per training partition. They do not establish robustness to backbone choice, repeated training, new sites, or altered gallery composition. No uncertainty interval for the difference between methods' AURCs is reported. The 199-identity reference measures a training-partition effect; it is not an alternative selective method. The score-only ablation and direction-specific thresholds were introduced after inspection of the primary test results and require confirmation on fresh data.

The local AG-ReID query and gallery counts differ from published descriptions, limiting direct comparisons. The official identity strings are disjoint between training and test, but no cross-session person mapping is available to verify physical-person disjointness. Shared video-local \texttt{P} codes are insufficient to resolve that issue. AG-ReID.v2 is also not an independent external dataset relative to AG-ReID because of the reported string overlap.

Calibration uses 30 AG-ReID identities, and direction-specific subsets contain approximately 200 queries. Several low-risk test cells contain fewer than five errors. Bootstrap intervals condition on the chosen model and threshold and can miss dependence across identity strings sharing a person or recording. They therefore should not be interpreted as comprehensive uncertainty estimates.

All evaluated protocols are closed-set. The study does not assess unknown-person rejection, open-set galleries, or changes in illumination and camera placement beyond the supplied splits. Attributes and an occlusion predictor are not included. Longer temporal observations could improve confidence, but would require a separate tracklet-level protocol such as those motivated by aerial--ground video benchmarks \citep{nguyen2025agvpreid}. The exploratory short-track analysis is retained in Appendix~\ref{app:tracks} for completeness. Finally, the logistic output is overconfident in intermediate probability bins and is not validated as a calibrated probability of correctness.

\section{Conclusions}
\label{sec:conclusion}

Post-hoc abstention reduces the number of incorrect automatic associations made by a frozen aerial--ground person retriever, at the cost of withholding correct matches. On the evaluated AG-ReID copy, the identity-score margin gives the lowest pooled AURC among the tested rules. At a 5\% empirical calibration target, it accepts 22.6\% of test queries with three errors. Seven-feature logistic regression accepts 40.7\% with 5.6\% pooled error, with different risks in the two camera directions. Crop measurements do not improve AURC over score-only logistic regression.

The separately trained AG-ReID.v2 experiment also favors the margin over the seven-feature model by AURC, but does not reproduce the latter's coverage advantage at the 5\% target. No finite-sample risk guarantee is established for either release. The findings support empirical selective retrieval with explicit reporting of coverage, accepted error counts, direction-specific risk, and calibration assumptions. Further evaluation requires independent data, repeated training, and a calibration procedure justified for dependent observations.

\section*{Declarations}

\paragraph{Author contributions.}
Conceptualization, methodology, software, validation, formal analysis, investigation, data curation, visualization, and writing---original draft preparation, Mohammad Sabbir Hossain, Md Rashidunnabi, Meer Shariful Haque, Mohammad Nurul Hassan, and Sadman Rashik. Mohammad Sabbir Hossain, Md Rashidunnabi, Meer Shariful Haque, Mohammad Nurul Hassan, and Sadman Rashik contributed equally to this work. All authors have read and approved the manuscript.

\paragraph{Funding.}
This research received no external funding.

\paragraph{Ethics statement.}
Not applicable. The study is a secondary analysis of the public AG-ReID releases. The dataset authors report that participant faces were pixelated and that ethics approval for the collection can be provided \citep{nguyen2023agreid}.

\paragraph{Informed consent.}
Not applicable.

\paragraph{Data and code availability.}
AG-ReID and AG-ReID.v2 are available through the dataset repositories at \url{https://github.com/huynguyen792/AG-ReID} and \url{https://github.com/huynguyen792/AG-ReID.v2}. The source code, fixed identity splits, and reference result files are publicly available at \url{https://github.com/MdRashidunnabi/calibration-guided-abstention}. Datasets, generated checkpoints, and cached embeddings are not included.

\paragraph{Acknowledgments.}
The authors used OpenAI Codex for grammar correction.

\paragraph{Conflicts of interest.}
The authors declare no conflicts of interest.

\section*{Abbreviations}
\noindent
\begin{tabular}{@{}ll}
ReID & Person re-identification\\
mAP & Mean average precision\\
AURC & Area under the risk--coverage curve\\
AUROC & Area under the receiver operating characteristic curve\\
ECE & Expected calibration error\\
UAV & Unmanned aerial vehicle\\
CCTV & Closed-circuit television
\end{tabular}

\appendix
\section{Exploratory Short-Track Analysis}
\label{app:tracks}

An exploratory appearance-and-time linker was applied to the AG-ReID embeddings. Frames were joined only when the frame gap was at most 90 and cosine similarity to the track's last embedding was at least 0.55. Identity labels were not used to form tracks. The reported output contains 653 aerial tracks and 570 CCTV tracks, with mean lengths 1.64 and 1.69. Replacing image decisions with track decisions changed accuracy from 0.681 to 0.685 and from 0.675 to 0.693, respectively. Random groups of the same sizes achieved approximately 0.37 accuracy. These results are exploratory: the short tracks, absence of repeated-run uncertainty, and incomplete specification of track-level aggregation prevent conclusions about temporal abstention. They do not enter the main confidence comparison.

\end{document}